\pdfoutput=1
\documentclass[11pt,letterpaper,logo,onecolumn,copyright]{template_from_google}
\usepackage{bm}
\usepackage{multirow}
\usepackage[authoryear,sort&compress,round]{natbib}
\let\cite\citep
\usepackage[capitalize,sort]{cleveref}
\crefname{section}{Sec.}{Secs.}
\Crefname{section}{Section}{Sections}
\crefname{table}{Tab.}{Tabs.}
\crefname{equation}{Eq.}{Eqs.}
\newcolumntype{Y}{>{\centering\arraybackslash}X}
\definecolor{rflashblue}{rgb}{0.91,0.95,0.98}
\definecolor{methodgreen}{RGB}{84,130,53}
\definecolor{methodgold}{RGB}{218,166,0}
\definecolor{methodorange}{RGB}{197,90,17}

\definecolor{darkblue}{rgb}{0.0,0.0,0.6}
\definecolor{darkred}{rgb}{0.7,0.0,0.0}
\hypersetup{
  pdffitwindow=true, pdfstartview=FitH, pdfnewwindow=true,
  colorlinks, linktocpage=true, linkcolor=darkred,
  urlcolor=darkblue, citecolor=darkblue
}

\renewcommand{\arraystretch}{1.08}
\makeatletter
\providecommand{\@LN}[2]{}
\makeatother

\graphicspath{{figures/}}
\renewcommand{\institutionlogo}{\includegraphics[height=30pt]{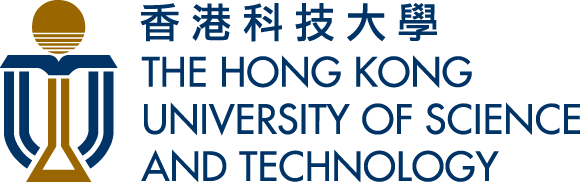}}

\title{RFlash: Fast and Effective Visual Rewards via~Parallel Question Answering}
\newcommand{\shorttitle}{RFlash}
\renewcommand{\today}{}

\author[1]{Fukang Li}
\author[1]{Kaibo Wang}
\author[1,*]{Yihong Luo}
\author[1]{Yang Xiang}
\affil[1]{Hong Kong University of Science and Technology}
\correspondingauthor{Yihong Luo (\href{mailto:yluocg@connect.ust.hk}{\texttt{yluocg@connect.ust.hk}})}
\hypersetup{
  pdftitle={RFlash: Fast and Effective Visual Rewards via Parallel Question Answering},
  pdfauthor={Fukang Li, Kaibo Wang, Yihong Luo, Yang Xiang}
}

\begin{abstract}
Reward models (RMs) based on vision-language models (VLMs)  effectively evaluate the real-world plausibility of generated images via multi-step question answering or Chain-of-Thought reasoning, yet producing discrete text step by step leads to high latency, scoring instability, weak guidance, and a lack of direct image gradients in online diffusion reinforcement learning (RL). To address these limitations, we introduce \textbf{RFlash}, a visual reward model that answers all evaluation questions in a single forward pass without generating any text. RFlash learns from rationales during training to retain reasoning ability, while omitting text generation at test time, and pairs learnable query tokens with conditional heads to progressively predict all answers. With single-pass inference and continuous expected rewards, RFlash eliminates re-run fluctuations and provides fine-grained within-group guidance, accelerating evaluation by $8.6\times$ while achieving $91.76\%$ violation recall and stronger correlation with human judgments than its multi-step teacher. In online diffusion RL, RFlash speeds up training by $2.73\times$, yields faster reward gains without extra reward hacking in group-based optimization, and enables direct pixel-gradient backpropagation, achieving higher rewards with lower FID drift.
\end{abstract}

\begin{document}
\maketitle

\vspace{-3mm}
\section{Introduction}
\label{sec:intro}
\enlargethispage{\baselineskip}
\noindent\begin{minipage}[b]{0.55\linewidth}
\setlength{\parskip}{7pt}
\hyphenpenalty=900
Reinforcement learning (RL) has driven progress in large language models~\cite{ouyang2022instructgpt,shao2024grpo,guo2025deepseekr1} and image generation~\cite{black2024ddpo,fan2023dpok,liu2025flowgrpo,luo2026itdm}.
As distillation reduces diffusion sampling to a few steps~\cite{luo2025tdm,luo2026vatdm}, reward evaluation can become a bottleneck in online RL.
Effective image RL therefore requires fast, reliable visual reward models.

Early visual reward models rely on discriminative encoders to directly predict preference scores~\cite{hessel2021clipscore,xu2023imagereward,wu2023hpsv2,kirstain2023pickapic}. While efficient, they offer limited ability to assess fine-grained structural and physical violations. Recent VLM-based reward models instead leverage multi-round question answering (QA) or Chain-of-Thought (CoT) reasoning to evaluate fine-grained aspects step by step and achieve strong alignment with human judgments~\cite{xu2026visionreward,wang2025unifiedreward,he2025videoscore2,fu2026terravis}.\strut\par\vspace{0pt}
\end{minipage}\hfill
\begin{minipage}[b]{0.42\linewidth}
  \captionsetup{type=figure,skip=8.7pt,justification=raggedright}
  \centering
  \includegraphics[width=\linewidth]{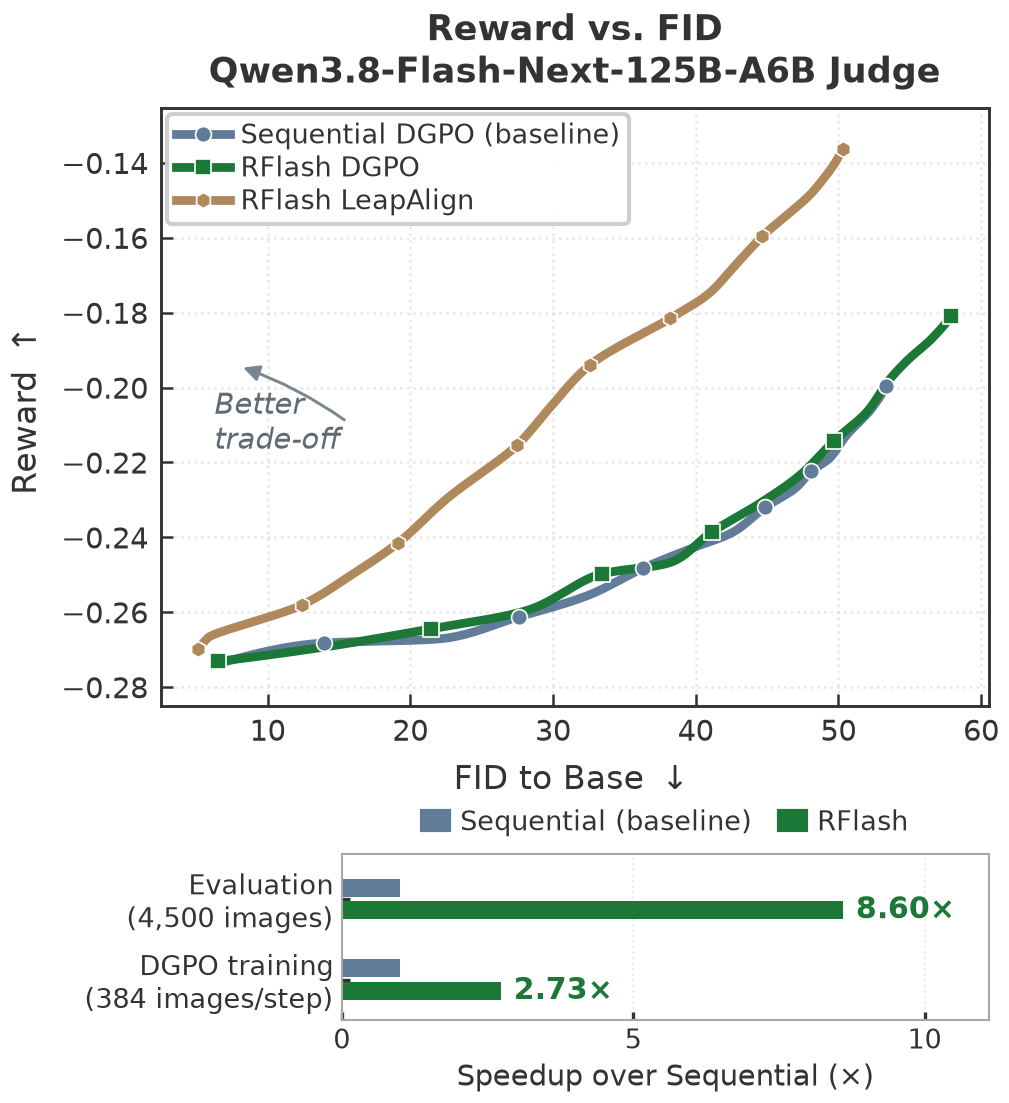}
  \caption{Reward--FID under Flash-Next. RFlash speeds up evaluation by $8.6\times$ and DGPO training by $2.73\times$.}
  \label{fig:reward_fid}
\end{minipage}

\noindent However, applying them directly to online RL leads to severe bottlenecks in both latency and \mbox{effectiveness}: (1) \textbf{latency}, token-by-token autoregressive decoding requires multiple sequential generation passes per image; and (2) \textbf{effectiveness}, sampled discrete judgments introduce scoring variance and frequent within-group reward ties, while preventing direct image-gradient \mbox{backpropagation}.

\begin{figure}[!t]
  \centering
  \captionsetup{width=0.85\linewidth}
  \includegraphics[width=0.85\linewidth]{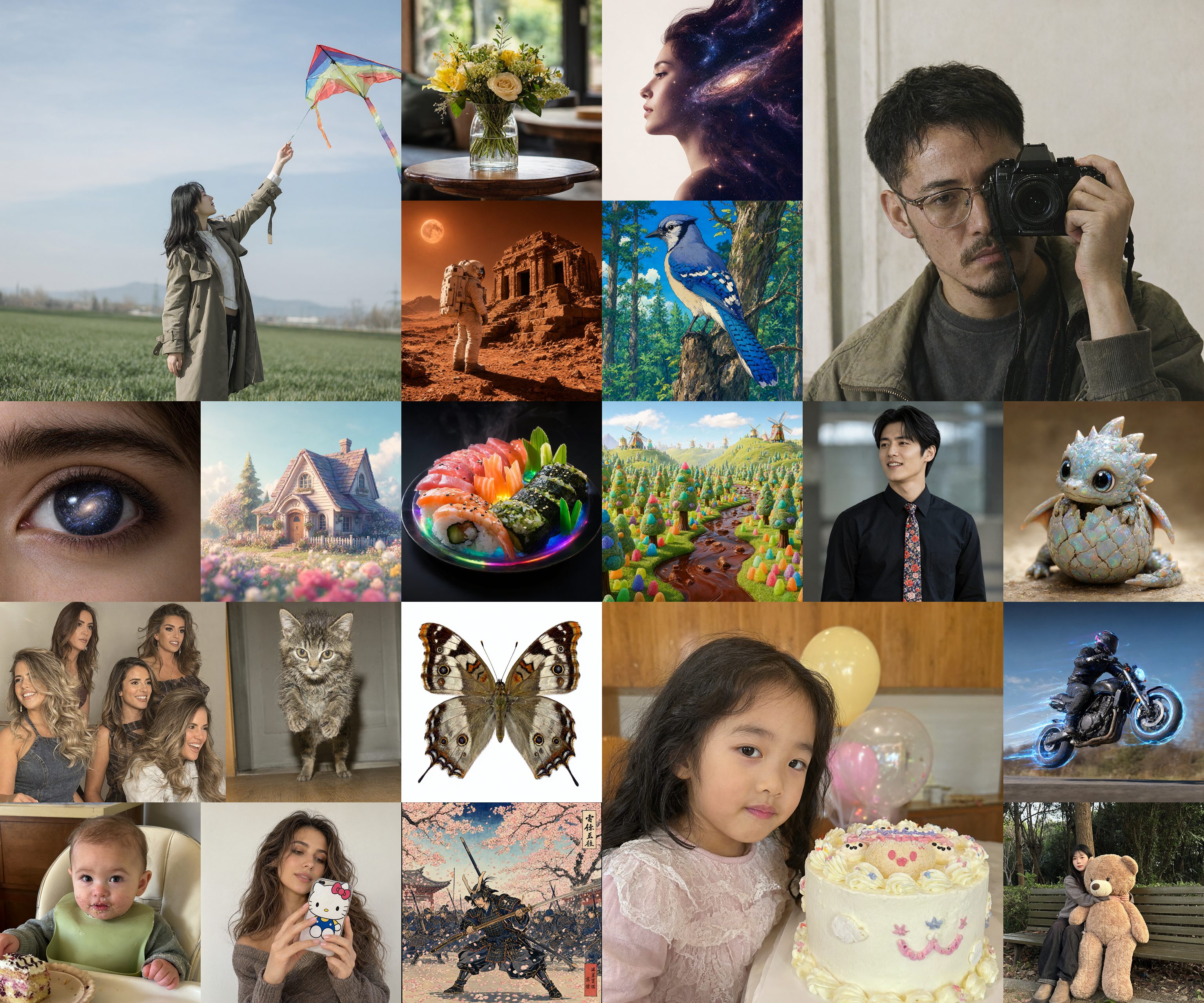}\par
  \caption{\textbf{Qualitative results of Qwen-Image-2.1}~\cite{qwen2026image21}
  fine-tuned with LeapAlign or DRTune, using RFlash as the reward model.}
  \label{fig:qwen_image_21_rflash_qualitative}
\end{figure}

To improve efficiency, recent methods convert autoregressive evaluation into parallel prediction, either by predicting scores directly through regression heads~\cite{wu2025editreward,liu2025videoreward} or by distilling reasoning-based and checklist-guided judgments into score distributions~\cite{jin2026zreward,cai2026checkdistill}. Although these approaches reduce decoding overhead, their inference outputs remain largely at the level of overall quality dimensions rather than individual visual violations, and their reasoning capacity is not explicitly retained during parallel readout. Consequently, neither the fine-grained evaluation structure nor the underlying reasoning ability is directly preserved in the reward predictions, limiting the specificity of feedback for image RL.

\begin{figure}[!t]
\centering
\includegraphics[width=\linewidth]{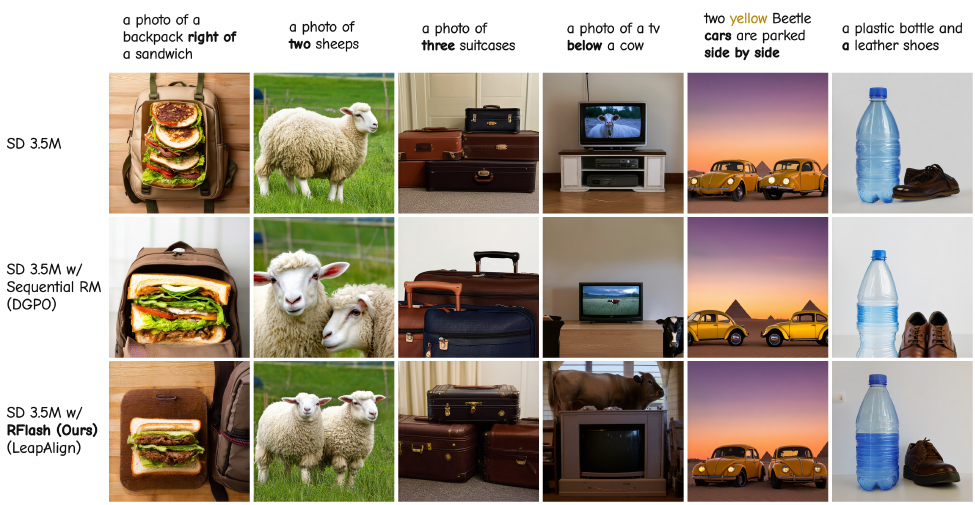}
\caption{Qualitative comparison of images generated by SD~3.5 Medium
before and after RL.
\textbf{Top:} the pretrained base model.
\textbf{Middle:} RL using DGPO with the sequential reward model.
\textbf{Bottom:} RL using LeapAlign with differentiable rewards
from RFlash (ours).}
\label{fig:qualitative_base_leapalign}
\end{figure}

To overcome high inference latency, scoring instability, and the lack of direct image gradients, we propose \textbf{RFlash}, an AR-native visual reward model that converts multi-round sequential VLM question answering into single-pass parallel prediction with minimal architectural modification.

Specifically, we introduce three core designs: (1) supervising rationale during training to internalize reasoning while performing direct parallel prediction at inference; (2) introducing question-dedicated learnable placeholders, paired with conditional classification heads; and (3) formulating a continuous, differentiable expected reward.

Through these designs, RFlash preserves the reasoning accuracy of multi-step QA without text decoding cost or extra reward hacking, outputs all judgments in a single forward pass to eliminate high latency and retest variance, and produces continuous rewards that both eliminate within-group ties and enable direct pixel-gradient backpropagation.

Extensive experiments demonstrate the efficiency and effectiveness of RFlash: in offline evaluation, RFlash accelerates evaluation by $8.6\times$, reduces both the retest change rate ($14.21\%$) and the within-group tie rate ($65.74\%$) to $0\%$, achieves $88.13\%$ accuracy and $91.76\%$ violation recall relative to sequential teacher labels, and surpasses the sequential teacher in human correlation ($0.5420$ vs.\ $0.5066$).

In online RL, RFlash speeds up group-based RL (DGPO~\cite{luo2025dgpo}, DiffusionNFT~\cite{zheng2026diffusionnft}) by $2.73\times$ and reduces reward variance by $30.0\%$ without inducing extra reward hacking. It also enables direct pixel-gradient backpropagation for RL (LeapAlign~\cite{leapalign2025}, DRTune~\cite{wu2024drtune}), achieving higher generation quality with substantially lower FID drift (\cref{fig:reward_fid,fig:qwen_image_21_rflash_qualitative,fig:qualitative_base_leapalign}).

\Needspace{4\baselineskip}
\noindent Our main contributions are as follows:
\begin{itemize}[itemsep=7pt]
  \item \textbf{Single-Pass Parallel QA Reward Model (RFlash):} Built on a ``rationale-internalized training, text-free inference'' framework while keeping the causal architecture unchanged, RFlash integrates learnable placeholders with progressive classification heads to evaluate all questions in a single forward pass, achieving reasoning accuracy with fast, deterministic scoring.
  \item \textbf{Continuous and Differentiable Expected Reward:} We convert conditional probabilities into a continuous expected reward, eliminating within-group ties while supporting direct pixel-gradient backpropagation to generated images.
  \item \textbf{Validation Across Image RL Paradigms:} We validate the efficiency of RFlash in group-ranking RL (DGPO, DiffusionNFT) with faster convergence and no extra reward hacking, and demonstrate in pixel-gradient RL (LeapAlign, DRTune) that it achieves higher generation quality with smaller distribution drift.
\end{itemize}

\Needspace{6\baselineskip}
\begingroup
\linespread{1.03}\selectfont
\section{Related Work}
\label{sec:related_work}

\noindent\textbf{Visual Generation Evaluation.}
Reward models for image generation and diffusion RL broadly fall into lightweight discriminative scorers and VLM-based evaluators. Early discriminative models rely on lightweight encoders (e.g., CLIPScore~\cite{hessel2021clipscore}, ImageReward~\cite{xu2023imagereward}, HPSv2~\cite{wu2023hpsv2}, and PickScore~\cite{kirstain2023pickapic}) to directly predict continuous scalar scores. These scores support policy optimization (e.g., DDPO~\cite{black2024ddpo}, Flow-GRPO~\cite{liu2025flowgrpo}, DGPO~\cite{luo2025dgpo}, and DiffusionNFT~\cite{zheng2026diffusionnft}), while their pixel gradients enable direct reward maximization (e.g., ReFL~\cite{xu2023imagereward}, DRaFT~\cite{clark2024draft}, DRTune~\cite{wu2024drtune}, Reward-Instruct~\cite{luo2025rewardinstruct}, and LeapAlign~\cite{leapalign2025}).
These lightweight models are fast but lack the reasoning capacity to detect fine-grained structural and physical defects.

To enable fine-grained assessment, recent works adopt VLM-based evaluators that verify detailed criteria via multi-round QA or CoT reasoning (e.g., VisionReward~\cite{xu2026visionreward}, UnifiedReward-Think~\cite{wang2025unifiedreward}, VideoScore2~\cite{he2025videoscore2}, EditScore~\cite{luo2025editscore}, SpatialReward~\cite{long2026spatialreward}, RationalRewards~\cite{wang2026rationalrewards}, and TerraVis~\cite{fu2026terravis}). Sampling discrete answers blocks direct image gradients and can produce inconsistent scores and frequent ties.

\noindent\textbf{Parallel Prediction and Reasoning Internalization.}
A learned surrogate can turn non-differentiable feedback on the final image into gradients for each denoising step~\cite{luo2026tdmr1}, but collecting that feedback from a sequential VLM still requires decoding.
Single-pass scorers avoid this cost by regressing scores directly from the final input token (e.g., ArmoRM~\cite{wang2024armorm}, VideoScore~\cite{he2024videoscore}, EditReward~\cite{wu2025editreward}) or from a few learnable query tokens (e.g., VideoReward~\cite{liu2025videoreward}, DeScore~\cite{wang2026descore}). In contrast, distribution-based evaluators compute probability-weighted expectations over discrete rating tokens at a single position (e.g., G-Eval~\cite{liu2023geval}, Q-Align~\cite{wu2023qalign}, VQAScore~\cite{lin2024vqascore}, DeQA-Score~\cite{you2025deqascore}). However, omitting reasoning supervision limits their fine-grained accuracy.

Recent methods internalize reasoning during training to avoid decoding at inference. GRM~\cite{yang2024grm} and JRM~\cite{yang2026jrm} use auxiliary explanation supervision to predict a scalar score, while Z-Reward~\cite{jin2026zreward} and CheckDistill~\cite{cai2026checkdistill} distill reasoning chains or checklists into score distributions for continuous RL rewards.

Overall scores can obscure which criteria an image violates.
RFlash predicts per-question violation and severity probabilities in one pass, then combines them into a differentiable expected reward for both group-based and pixel-gradient~RL.

\Needspace{6\baselineskip}
\begin{figure}[!t]
\centering
\includegraphics[width=\linewidth]{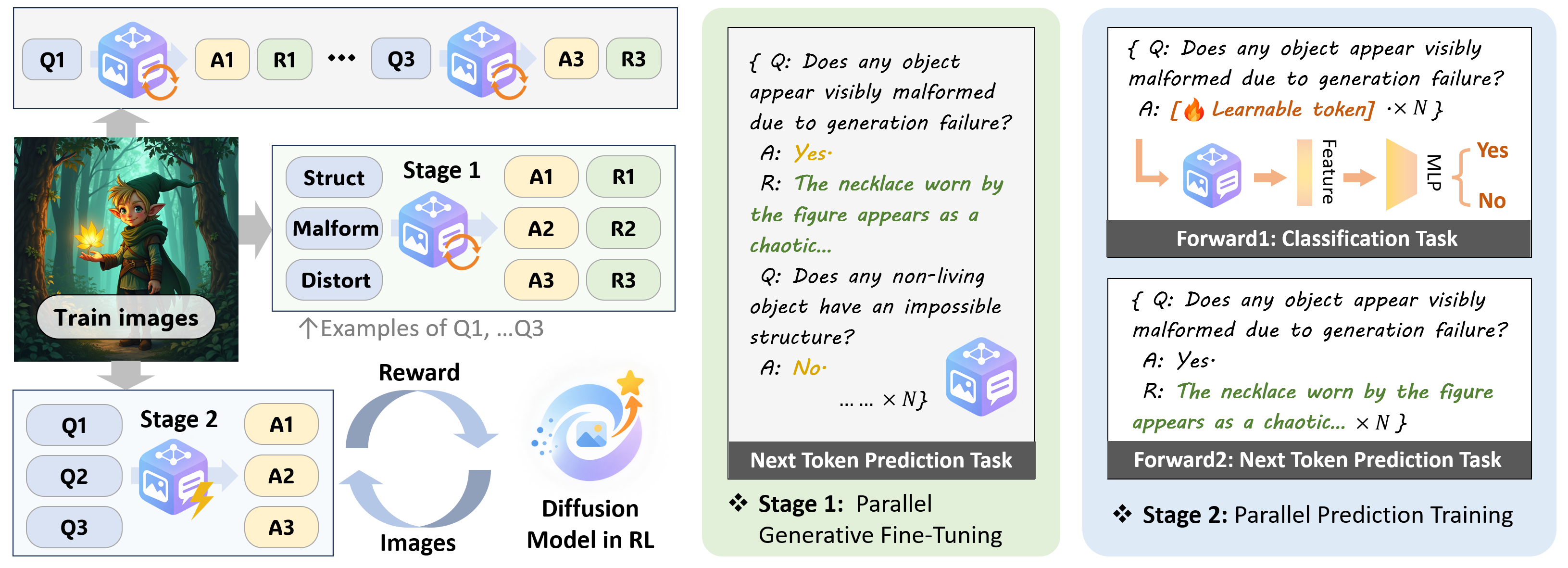}
\caption{\textbf{Overview of RFlash.}
\textbf{Left:} From sequential QA to parallel prediction for diffusion RL.
\textbf{Center:} Stage~1 jointly learns
\textcolor{methodgold}{\textbf{answers}} and
\textcolor{methodgreen}{\textbf{rationales}} via next-token prediction.
\textbf{Right:} Stage~2 uses two training forwards for classification with
\textcolor{methodorange}{\textbf{learnable tokens}} and auxiliary
\textcolor{methodgreen}{\textbf{rationale prediction}}.
At inference, classification alone enables fast, single-pass scoring.}
\label{fig:method}
\end{figure}

\section{Method}
\label{sec:method}

\noindent We first examine the limitations of sequential VLM evaluation in online image reinforcement learning (RL) (\cref{sec:preliminaries}), including (a) high latency, (b) sampling variance, (c) discrete reward ties, and (d) lack of direct image gradients. To overcome these bottlenecks, we convert sequential VLM evaluation into RFlash, a reward model directly usable for RL, via a two-stage training framework (\cref{fig:method}): \emph{Parallel Generative Fine-Tuning} first trains the model to jointly generate all answers and rationales in a single pass (\cref{sec:stage1}), and \emph{Parallel Prediction Training} then couples learnable-token classification with reasoning regularization to predict all answer probabilities in parallel (\cref{sec:stage2}). Finally, we apply RFlash to online image RL, providing fast, stable rewards and direct image gradients (\cref{sec:reward_design}).

\Needspace{6\baselineskip}
\subsection{Limitations of Sequential Evaluation}
\label{sec:preliminaries}

\noindent\textbf{Sequential QA Evaluation.}
While VLMs possess strong visual understanding, existing VLM evaluators rely primarily on multi-round sequential question answering (QA)~\cite{xu2026visionreward,wang2025unifiedreward,fu2026terravis}. Following TerraVis~\cite{fu2026terravis}, sequential evaluation proceeds in three stages:
\begin{enumerate}[label=(\roman*),leftmargin=2.25em,topsep=2pt,itemsep=3pt,parsep=0pt,partopsep=0pt]
\item The VLM first checks image eligibility ($Q_0, A_0$), distinguishing meaningful scenes from uninformative color blocks.
\item For eligible images, it evaluates 18 questions about potential violations $Q_i$ ($i = 1, \dots, 18$), outputting a binary judgment $A_i \in \{\text{Yes}, \text{No}\}$ and visual evidence $R_i$ (\cref{fig:method}).
\item For each violation detected in Stage~(ii), the VLM grades its severity $A_i^d \in \{\text{major}, \text{minor}\}$ with a rationale $R_i^d$ ($i = 1, \dots, 18$).
\end{enumerate}

\noindent\textbf{Reward Formulation.}
This hierarchical evaluation defines a scalar reward: ineligible images incur a fixed $-1/3$ penalty, while each question scores $s_i \in \{0, -0.5, -1\}$ for no, minor, and major violations, respectively:
\begin{equation}
R(x) = \frac{1}{18}\sum_{i=1}^{18} s_i\,\mathbb{I}(a_0 = 1) - \frac{1}{3}\,\mathbb{I}(a_0 = 0),
\label{eq:hard_reward}
\end{equation}
where $a_0 \in \{1, 0\}$ indicates image eligibility (and $1/0$ similarly denotes yes/no below). Our formulation introduces two key designs:
\begin{enumerate}[label=(\arabic*),leftmargin=2.25em,topsep=2pt,itemsep=3pt,parsep=0pt,partopsep=0pt]
\item We replace the original TerraVis exponential score $\exp\bigl(\sum_{i=1}^{18} s_i\bigr)$ with a linear average $\frac{1}{18}\sum_{i=1}^{18} s_i$, since exponential decay saturates near $0$ on multi-violation images and flattens gradient discriminability, whereas linear averaging provides uniform optimization signals across defect counts.
\item We set the ineligibility penalty ($a_0 = 0$) to $-1/3$ rather than the theoretical minimum $-1$ of eligible images ($a_0 = 1$): empirically, eligible rewards follow $-0.222 \pm 0.119$ and virtually never reach $-1$, so $-1/3$ matches their practical lower bound; moreover, an outlier $-1$ penalty causes the $\sim 3\%$ ineligible samples to inflate within-group variance by $1.5\times$ and dilute $\sim 18\%$ of the advantage signal (vs.\ $2\%$ under $-1/3$), weakening optimization on eligible images.
\end{enumerate}

\Needspace{8\baselineskip}
\noindent\textbf{Limitations in Image RL.}
Despite its assessment quality, applying sequential QA directly to online RL faces four bottlenecks:
(1) \emph{High latency}: repeatedly querying multi-round QA on RL rollouts incurs prohibitive latency;
(2) \emph{High variance}: stochastic autoregressive (AR) sampling introduces reward variance across runs, destabilizing policy updates;
(3) \emph{Discrete rewards}: binary decisions produce coarse reward tiers and frequent within-group ties, weakening relative ranking signals;
and (4) \emph{Lack of direct gradients}: discrete AR sampling blocks pixel-level gradients $\partial R / \partial x$, precluding backpropagation-based (BP) RL algorithms.

\subsection{Two-Stage Training}
\label{sec:two_stage}

\noindent Under the sequential protocol, auditing all 19 questions and their severities requires $19 + N$ ($N \le 18$) separate generation passes per image, each decoding tokens autoregressively. As shown in \cref{fig:method}, we first compress these passes into one generation run via \emph{Parallel Generative Fine-Tuning} (\cref{sec:stage1}), and then eliminate text decoding via \emph{Parallel Prediction Training} (\cref{sec:stage2}) so that all answers are predicted in a single forward pass.

\subsubsection{Parallel Generative Fine-Tuning}
\label{sec:stage1}

\noindent To enable joint multi-question evaluation in one generation pass, we upsample defect-rich images, merge all per-image outputs into one JSON target, and fine-tune the VLM on both answers ($A$) and rationales ($R$) via next-token prediction:
(1) \emph{Initial Data Pool}: Using Flash-Next under the sequential pipeline, we annotate $180{,}000$ images from DiffusionDB, ProGamerGov Synthetic, HPDv2, Simulacra, and UniGenBench ($19 + N$ generation passes per image).
(2) \emph{Reweighted Sampling}: The initial pool contains $66.64\%$ no-violation, $5.15\%$ minor-violation, and $28.21\%$ major-violation labels. Since RL rollouts contain more defects, we sample $60{,}000$ images without replacement using weights $1 + \alpha_1 N_1 + \alpha_2 N_2$ ($\alpha_1 = 2, \alpha_2 = 1$), where $N_1$ and $N_2$ are minor and major violation counts, shifting the label distribution to $45.79\%$, $10.20\%$, and $44.01\%$.
(3) \emph{Sample Concatenation}: All $19 + N$ questions, answers, and rationales per image are concatenated into a single JSON target for joint generation.
(4) \emph{Model Training}: We fine-tune the model with standard autoregressive cross-entropy loss. The resulting Stage~1 model (Joint-AR) exceeds $85\%$ in accuracy and violation recall with improved human correlation (\cref{tab:main_offline}), providing a strong initialization for Stage~2.

\subsubsection{Parallel Prediction Training}
\label{sec:stage2}

\noindent While Stage~1 unifies evaluation into one generation pass, token-by-token AR decoding remains slow and blocks pixel gradients. Stage~2 therefore trains single-prefill parallel classification alongside an auxiliary reasoning task that internalizes the reasoning process (\cref{fig:method}, right).

\noindent\textbf{Parallel Classification with Auxiliary Reasoning.}
We divide each Stage~1 sample into two forward tasks:
(1) \emph{Given questions, output answers}: Given the concatenated sequence $[Q_i, a'_i]$ with learnable placeholder tokens $a'_i$, the VLM feature $\bm{v}(a'_i)$ encodes predictive information for the answer $a_i$. We decode $\bm{v}(a'_i)$ via a learnable MLP head, $\text{MLP}(\bm{v}(a'_i))$, under cross-entropy loss $\mathcal{L}_{\text{cls}}(x)$. At inference, a single forward pass extracts $\bm{v}(a'_i)$ to directly output continuous probabilities for all questions, providing fine-grained ranking signals.
(2) \emph{Given questions and answers, output evidence and rationales}: Given the parallel sequence $[Q, A, R]$, we apply the standard next-token prediction loss $\mathcal{L}_{\text{rsn}}(x)$ on the rationale tokens $R$. Used solely as training regularization and discarded at inference, this branch guides the model to ground its classifications in visual evidence rather than memorizing labels, retaining reasoning accuracy at zero inference cost.

\Needspace{5\baselineskip}
\noindent\textbf{Architecture Design.}
Two structural designs further improve accuracy:

\noindent (1) \emph{Independent learnable tokens}: We assign a dedicated learnable token $a'_i$ to each of the 19 questions rather than sharing one token, preventing feature interference across distinct visual criteria (e.g., hand anatomy, object contact, global perspective). Moreover, each placeholder $a'_i$ is placed immediately after its corresponding question $Q_i$ rather than grouped at the sequence end, allowing causal attention to extract localized question rules and visual features without long-range cross-question interference, while reusing native token embeddings plus learnable offsets to avoid vocabulary expansion.

\noindent (2) \emph{Two-step MLP head}: Instead of a flat 3-way classifier over no/minor/major violations, $\text{MLP}(\bm{v}(a'_i))$ sequentially predicts (A) violation presence and (B) violation severity:
\begin{equation}
\bm{v}_i^A = \text{MLP}_A\big(\bm{v}(a'_i)\big), \qquad \bm{v}_i^B = \text{MLP}_B\big([\bm{v}(a'_i), \bm{v}_i^A]\big).
\label{eq:h19_readout}
\end{equation}
Following a causal ``detect-then-grade'' order, Step~(A) aggregates all defective samples for binary violation detection, reducing detection difficulty and improving recall. During training, $\mathcal{L}_{\text{cls}}(x)$ follows the hierarchical label structure: all images supervise the eligibility head, only eligible images supervise the 18 detection heads $\text{MLP}_A$, and only detected violations supervise the severity heads $\text{MLP}_B$, preventing non-violating samples from diluting severity boundary learning. Combining both tasks yields the Stage~2 training objective:
\begin{equation}
\mathcal{L}_{\text{pred}}(x) = \mathcal{L}_{\text{cls}}(x) + w_{\text{rsn}}\,\mathcal{L}_{\text{rsn}}(x).
\label{eq:stage2_total}
\end{equation}
Parallel Prediction Training reaches  $88.13\%$ accuracy and $91.76\%$ violation recall, and improves human correlation $\rho$ by $0.035$  ($+7.0\%$ relative) over the sequential teacher (\cref{tab:main_offline}), showing stronger human-world consistency.

\subsection{Applying RFlash to Image RL}
\label{sec:reward_design}

\noindent\textbf{Expected Reward.}
Replacing $19 + N$ AR passes with one deterministic forward pass resolves both high latency and sampling variance: RL scoring per-step drops from $311\text{s}$ to $41\text{s}$ ($2.73\times$ end-to-end speedup), and the retest score-change rate drops from $14.21\%$ to $0\%$, with the mean absolute reward difference dropping from $0.01109$ to $0$ (\cref{tab:noise_ties}).

Using the single-pass eligibility probability $p_0 = P(a_0 = 1)$, violation probabilities $p_i = P(a_i = 1)$, and conditional severity probabilities $q_i = P(A_i^d = \text{major} \mid a_i = 1)$, we rewrite \cref{eq:hard_reward} as a continuous expected reward. With the 18-question expected reward on eligible images defined as $R_{\text{elig}}(x) = -\frac{1}{18}\sum_{i=1}^{18} p_i(0.5 + 0.5\,q_i)$, the final reward is:
\begin{equation}
R_{\text{exp}}(x) = p_0\,R_{\text{elig}}(x) - \frac{1}{3}(1 - p_0).
\label{eq:expected_reward}
\end{equation}
As shown in \cref{fig:reward_fid,fig:reward_fid_qwen}, $R_{\text{exp}}(x)$ supports two mainstream families of image RL:

\noindent\textbf{Group-Based RL (e.g., DGPO).}
Continuous probabilities turn subtle visual improvements into smooth reward gains, reducing the within-group tie rate across 24 candidates from $65.74\%$ under sequential evaluation to $0\%$ (\cref{tab:noise_ties}) and surpassing 300-step teacher training in 240 steps.

\noindent\textbf{Gradient-Based RL (e.g., LeapAlign).}
Whereas discrete AR sampling blocks backpropagation, $R_{\text{exp}}(x)$ is computed from continuous probabilities, providing direct image gradients $\nabla_x R_{\text{exp}}(x)$ to repair local defects. For ineligible images ($p_0 \to 0$), $p_0$ suppresses unsupervised gradients from the 18 violation heads. Together, these properties preserve high visual quality with minimal distribution drift.

\Needspace{13\baselineskip}
\section{Experiments}
\label{sec:experiments}

\noindent We evaluate RFlash on both offline reward model benchmarks and online image RL training. We detail the experimental setup in \cref{sec:exp_setup}, report reward model performance in \cref{sec:exp_main_offline}, evaluate online RL performance, stability, and generalization in \cref{sec:exp_online_rl}, and present ablation studies in \cref{sec:exp_ablations}.

\begin{table}[!htbp]
\centering
\caption{Classification accuracy (\%), violation recall (\%), human preference correlation ($\rho$), and 4,500-image evaluation time.}
\label{tab:main_offline}
\small
\setlength{\tabcolsep}{5pt}
\begin{tabularx}{\linewidth}{lYYYYYY}
\toprule
\textbf{Method}
& \textbf{Acc.}\,$\uparrow$
& \textbf{Viol.}\,$\uparrow$
& \textbf{Min./Maj.}\,$\uparrow$
& \textbf{Hum.\,$\rho$}\,$\uparrow$
& \textbf{Time}\,$\downarrow$
& \textbf{Speed}\,$\uparrow$ \\
\midrule
TerraVis
& --- & --- & ---
& 0.5066 & 3580.7s & $1.00\times$ \\

Joint-AR
& 85.75 & 86.30
& \textbf{57.51}/82.05
& 0.5098 & --- & --- \\

RFlash-3Class
& \textbf{88.57} & 90.63
& 53.66/87.50
& 0.5398 & 415.3s & $8.62\times$ \\

RFlash-2Class
& 88.13 & 91.54
& 55.25/87.93
& 0.5397 & 415.2s & $8.62\times$ \\

\rowcolor{rflashblue}
\textbf{RFlash}
& 88.13 & \textbf{91.76}
& 54.52/\textbf{88.15}
& \textbf{0.5420} & 416.3s & $8.60\times$ \\
\bottomrule
\end{tabularx}
\end{table}

\subsection{Experimental Setup}
\label{sec:exp_setup}

\subsubsection{Reward Model Setup}
\label{sec:rm_setup}

\noindent\textbf{Training Setup.}
Using Qwen3.8-Flash-Next (125B-A6B) as the backbone, we train Joint-AR (Stage~1), RFlash (Stage~2), and its head variants separately, each for one epoch (900 steps; batch size 64) on $57{,}600$ reweighted high-violation images with LoRA ($r=32, \alpha=64$). Ablations use an equal-sized natural-distribution split.

\noindent\textbf{Evaluation Metrics.}
We evaluate: (1) \emph{Label accuracy} on an unseen test split, reporting overall accuracy, violation recall, and minor/major violation recall against sequential teacher labels; and (2) \emph{Human consistency and speed} on the official 4,500-image TerraVis benchmark (500 COCO-T2I and 4,000 GenAI-Bench images), measuring Spearman correlation $\rho$ with human ratings and vLLM evaluation time.

\subsubsection{RL Setup}
\label{sec:rl_setup}

\noindent\textbf{Training Setup.}
We train SD3.5-Medium with LoRA ($r=64, \alpha=128$), 25-step Euler sampling, and a $15\%$ dynamic gradient-norm KL constraint across two RL paradigms: (1) \emph{Group-based RL}, using DGPO~\cite{luo2025dgpo} and extending to DiffusionNFT~\cite{zheng2026diffusionnft}; and (2) \emph{Gradient-based RL}, using LeapAlign~\cite{leapalign2025} and extending to DRTune~\cite{wu2024drtune}. All methods are trained with 384 images per step ($16\text{ prompts}\times 24\text{ candidates}$ for group-based RL; $384\text{ prompts}\times 1\text{ image}$ for gradient-based RL); all methods train for 300 steps except DRTune, which trains for 600 steps due to slower updates to better demonstrate its performance.

\noindent\textbf{Evaluation Metrics.}
Every 20 steps, we generate 800 images from 400 unseen test prompts under fixed seeds and report average rewards under  Flash-Next and Qwen3.5-397B-A17B, alongside FID relative to the base distribution.

\begin{table}[!htbp]
\centering
\caption{Comparison of retest noise and within-group ties during RL training.}
\label{tab:noise_ties}
\small
\setlength{\tabcolsep}{5pt}
\begin{tabularx}{\linewidth}{lYYYYY}
\toprule
\textbf{Method} & \textbf{Retest}\,$\downarrow$ & \textbf{$|\Delta R|$}\,$\downarrow$ & \textbf{Uniq./24}\,$\uparrow$ & \textbf{Ties}\,$\downarrow$ & \textbf{Tie-Brk.}\,$\uparrow$ \\
\midrule
TerraVis & 14.21\% & 0.01109 & 3.59/24 & 65.74\% & 50.00\% \\
\rowcolor{rflashblue}
\textbf{RFlash} & \textbf{0.00\%} & \textbf{0.00000} & \textbf{24.00/24} & \textbf{0.00\%} & \textbf{75.40\%} \\
\bottomrule
\end{tabularx}
\end{table}

\Needspace{7\baselineskip}
\subsection{Results on Reward Model}
\label{sec:exp_main_offline}

\begin{table}[!htbp]
\centering
\caption{Comparison between static and online-updated RFlash on the 384 per-step training rollout images during RL (Image Ranking Correlation $\rho$, Accuracy (\%), and Recall (\%)); the last column reports the arithmetic mean over all 80 consecutive steps (Steps 121--200).}
\label{tab:online_rm}
\footnotesize
\setlength{\tabcolsep}{3.6pt}
\resizebox{\textwidth}{!}{%
\begin{tabular}{ll*{10}{c}}
\toprule
\textbf{Model} & \textbf{Metric} & \textbf{Step 121} & \textbf{Step 130} & \textbf{Step 140} & \textbf{Step 150} & \textbf{Step 160} & \textbf{Step 170} & \textbf{Step 180} & \textbf{Step 190} & \textbf{Step 200} & \textbf{121--200 Mean} \\
\midrule
\multirow{3}{*}{Static RFlash} & $\rho$ & 0.9282 & 0.9020 & \textbf{0.9339} & 0.9085 & 0.8744 & 0.8911 & \textbf{0.9014} & \textbf{0.8890} & 0.8838 & 0.8783 \\
 & Accuracy & 91.81 & 89.87 & 93.20 & 93.16 & 93.50 & 94.76 & 94.57 & 92.12 & 92.50 & 92.57 \\
 & Recall & 89.09 & \textbf{87.76} & 82.49 & 80.78 & 82.99 & \textbf{81.51} & \textbf{83.43} & \textbf{85.55} & \textbf{86.19} & \textbf{83.19} \\
\midrule
\multirow{3}{*}{Online RFlash} & $\rho$ & 0.9282 & \textbf{0.9037} & 0.9278 & \textbf{0.9105} & \textbf{0.8822} & \textbf{0.8999} & 0.8978 & 0.8865 & \textbf{0.8994} & \textbf{0.8911} \\
 & Accuracy & 91.81 & \textbf{90.42} & \textbf{93.45} & \textbf{93.82} & \textbf{93.86} & \textbf{95.24} & \textbf{95.19} & \textbf{93.11} & \textbf{93.24} & \textbf{93.48} \\
 & Recall & 89.09 & 84.46 & 82.49 & \textbf{80.99} & \textbf{85.15} & 80.27 & 80.12 & 83.76 & 84.90 & 81.99 \\
\bottomrule
\end{tabular}%
}
\end{table}

\noindent\textbf{Accuracy and Violation Recall.}
The untuned base VLM fails to handle all questions in one generation pass ($65.47\%$ accuracy, $7.92\%$ violation recall). Stage~1 Parallel Generative Fine-Tuning (Joint-AR) raises accuracy and violation recall to $85.75\%$ and $86.30\%$ (\cref{tab:main_offline}), confirming effective joint multi-question discrimination. Stage~2 Parallel Prediction Training (RFlash) further eliminates text decoding while boosting accuracy to $88.13\%$, overall violation recall to $91.76\%$ ($+5.46\%$), and major recall by $+6.10\%$.

\noindent\textbf{Human Correlation.}
Constrained by discrete tiers and score ties, sequential evaluation achieves $\rho = 0.5066$ with human ratings, and Stage~1 reaches $0.5098$ (\cref{tab:main_offline}). Using the continuous expected reward for fine-grained defect ranking, RFlash lifts human correlation to $0.5420$.

\noindent\textbf{Evaluation Speed.}
On the 4,500-image benchmark, sequential evaluation requires $19 + N$ generation passes per image and takes $3580.7\text{s}$, whereas RFlash predicts all outputs in one forward pass in $416.3\text{s}$ ($8.60\times$ speedup; \cref{tab:main_offline}).

\subsection{Results on RL}
\label{sec:exp_online_rl}

\subsubsection{RL Performance}
\label{sec:rl_perf}

\begin{figure}[!htb]
\centering
\captionsetup{skip=5pt,justification=raggedright}
\begin{minipage}[b]{0.385\linewidth}
  \centering
  \includegraphics[width=\linewidth]{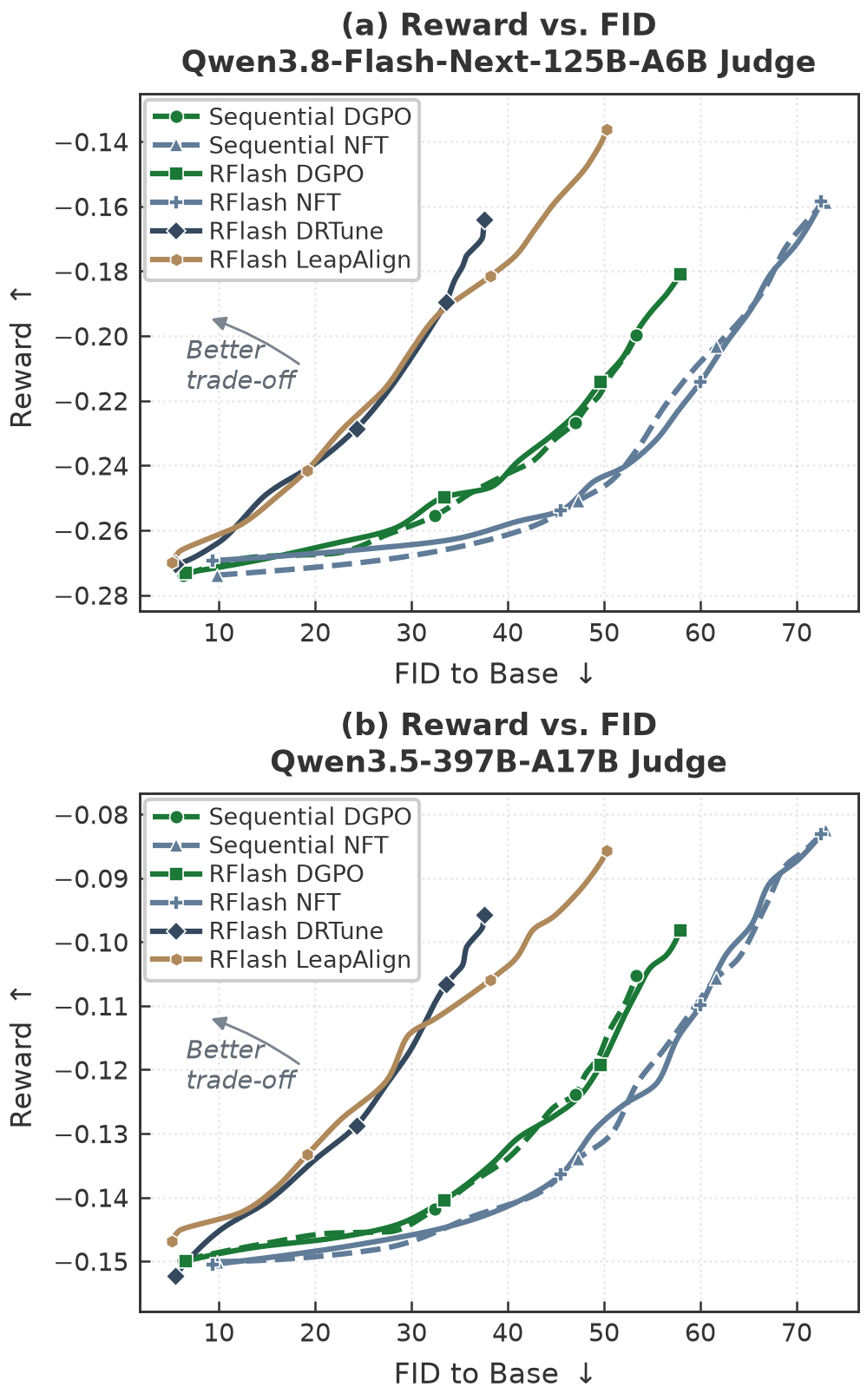}
  \caption{Reward--FID curves under Flash-Next and Qwen3.5-397B-A17B.}
  \label{fig:reward_fid_qwen}
\end{minipage}\hfill
\begin{minipage}[b]{0.5934\linewidth}
  \centering
  \includegraphics[width=\linewidth]{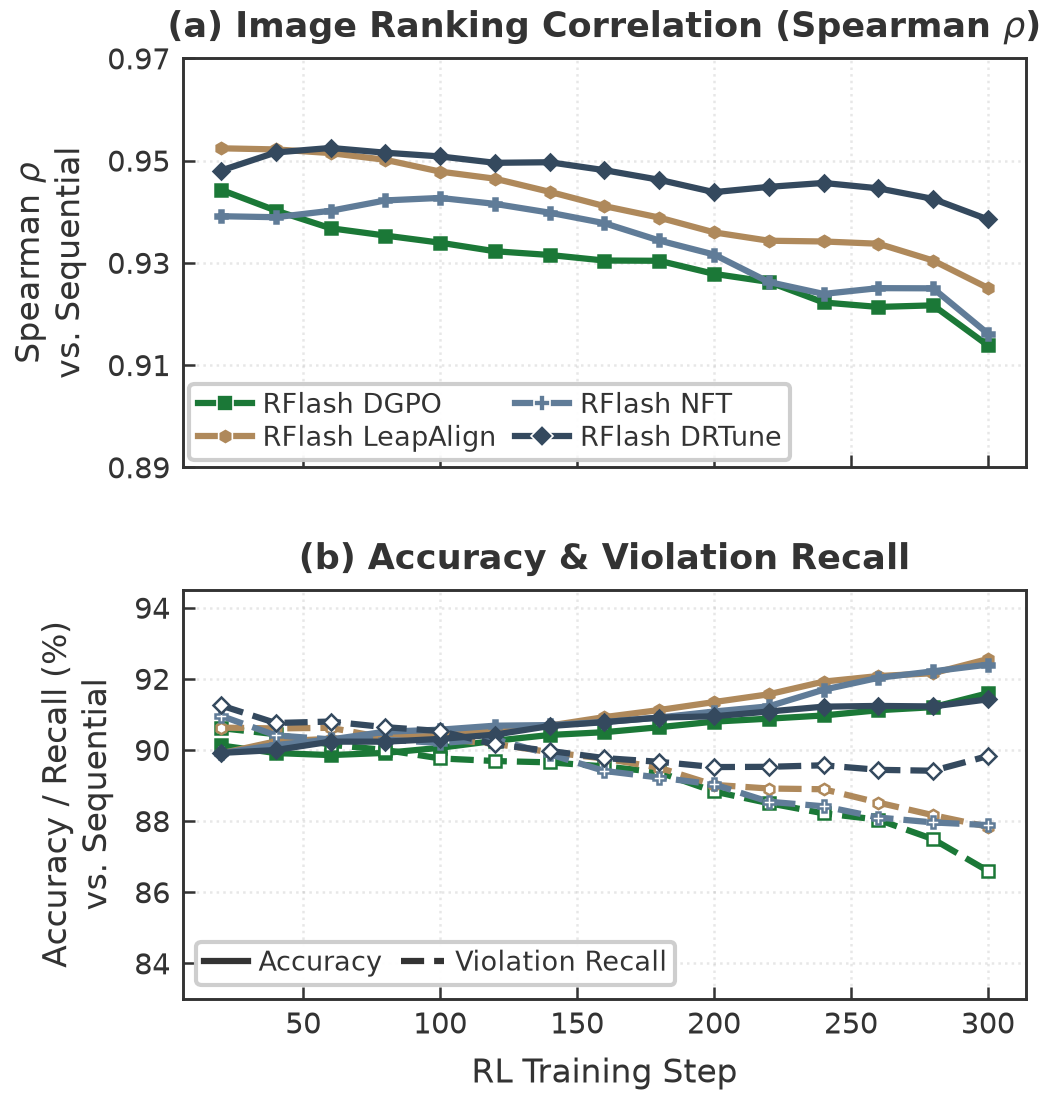}
  \caption{RFlash vs.\ the sequential teacher during RL. (a)~Rank correlation. (b)~Accuracy and violation recall.}
  \label{fig:drift_analysis}
\end{minipage}
\end{figure}

\noindent\textbf{RFlash DGPO vs.\ Sequential DGPO.}
Under both Flash-Next and Qwen3.5-397B-A17B evaluations, RFlash DGPO closely matches the Reward--FID trajectory of Sequential DGPO (\cref{fig:reward_fid_qwen}), maintaining the same resistance to reward hacking while reducing per-step scoring time from $311\text{s}$ to $41\text{s}$ ($2.73\times$ training speedup; \cref{fig:reward_fid}). Across the 300-step run, RFlash lowers batch reward variance by $30.0\%$ for smoother policy updates and raises the advantage RMS on eligible images from $0.641$ to $0.692$, surpassing 300-step Sequential DGPO in just 240 steps. At 300 steps, it further improves the reward from $-0.1997$ with Sequential DGPO to $-0.1810$. Overall, RFlash substantially improves RL training efficiency and accelerates reward gains without compromising training stability.

\noindent\textbf{RFlash LeapAlign.}
While sequential evaluation cannot provide image gradients for LeapAlign, RFlash backpropagates pixel gradients directly to the diffusion model. In \cref{fig:reward_fid,fig:reward_fid_qwen}, RFlash LeapAlign lies strictly to the upper-left of all DGPO curves: at the 300-step reward level of DGPO, Sequential DGPO and RFlash DGPO incur large FID drift ($53.32$ and $57.89$), whereas RFlash LeapAlign reaches the same or higher reward ($-0.1799$ to $-0.1694$) in 200--240 steps with much lower FID ($38.21\text{--}42.70$), indicating that direct image gradients repair visual defects with far less distribution drift than scalar trial-and-error ranking. Qualitatively (\cref{fig:qualitative_base_leapalign}), while the pretrained base model exhibits anatomical distortions and implausible object interactions, and Sequential DGPO only partially corrects them with noticeable style shifts, RFlash LeapAlign precisely repairs fine-grained structural and physical defects while faithfully preserving the original visual composition and realism.

\noindent\textbf{Extension Validation.}
RFlash generalizes across additional RL algorithms (\cref{fig:reward_fid_qwen}):
\begin{enumerate}[label=(\arabic*),leftmargin=2.25em,topsep=2pt,itemsep=3pt,parsep=0pt,partopsep=0pt]
\item In group-based DiffusionNFT, RFlash closely tracks the sequential teacher's trajectory with steady reward gains (reaching $-0.1585$ at Step~300 vs.\ $-0.1586$ for the sequential teacher at $7.6\times$ faster scoring).
\item In gradient-based DRTune, RFlash maintains a low FID of $31.41$ at Step~300 ($-0.1983$ reward) and $37.54$ at Step~600 while reaching a final reward of $-0.1641$.
\end{enumerate}

\subsubsection{Mechanism and Stability Analysis}
\label{sec:rl_mechanism}

\noindent\textbf{Eliminating Retest Noise and Ties.}
A 5-run retest audit on generated images (\cref{tab:noise_ties}) explains why RFlash lowers reward variance and boosts advantage magnitude in \cref{sec:rl_perf}. Sequential evaluation suffers from a $14.21\%$ score-change rate, a $0.01109$ mean absolute reward difference, and $65.74\%$ tied pairs per 24-image group. In contrast, RFlash's deterministic single-pass inference and continuous probabilities eliminate these to $0\%$, while achieving $75.40\%$ tie-break accuracy on teacher-tied pairs.

\noindent\textbf{Training Stability and Online Update.}
On the 800 held-out test images across all 300 RL steps, static RFlash maintains $0.91\text{--}0.96$ ranking correlation and $89.6\%\text{--}92.6\%$ accuracy with the sequential teacher without decay (\cref{fig:drift_analysis}).

Evaluated on the 384 per-step training rollout images across all 80 consecutive steps from Step~121 to 200 (\cref{tab:online_rm}), online teacher relabeling and fine-tuning improves the 80-step mean accuracy by less than $1\%$ ($92.57\% \to 93.48\%$) with slightly lower recall ($83.19\% \to 81.99\%$), confirming that static RFlash is already robust to policy distribution shifts.

\Needspace{10\baselineskip}
\subsubsection{Performance on Out-of-Domain Metrics}
\label{sec:sd35_public_benchmarks}

We compare RFlash LeapAlign and RFlash DRTune with Sequential DGPO on SD3.5-Medium~\cite{stability2024sd35} using metrics outside the visual plausibility objective.
In both tables, higher scores are better. \textbf{Bold} and \underline{underlining} mark the best and second-best scores among fine-tuned models.

\begingroup
\renewcommand{\arraystretch}{1.38}
\setlength{\intextsep}{12pt plus 1pt minus 1pt}
\captionsetup[table]{skip=6pt}

Both RFlash variants outperform Sequential DGPO on all three compositional generation benchmarks and achieve higher OCR scores (\cref{tab:sd35_task_performance}).
The gains extend to every reported preference metric on DrawBench and HPDv2 and to text--image alignment on HPDv2 (\cref{tab:sd35_quality_preference}).
Image quality results vary by metric and dataset.

\begin{table}[!htbp]
\centering
\caption{\textbf{Composition and text rendering.} We evaluate composition on GenEval~\cite{ghosh2023geneval}, DPG-Bench~\cite{hu2024ella}, and T2I-CompBench v1~\cite{huang2023t2icompbench} and use OCR to assess text rendering.}
\label{tab:sd35_task_performance}
\footnotesize
\setlength{\tabcolsep}{2.0pt}
\begin{tabular*}{\textwidth}{@{\extracolsep{\fill}}l*{9}{r}@{}}
\toprule
 & \multicolumn{8}{c}{Compositional image generation} & \multicolumn{1}{c}{Text rendering} \\
\cmidrule(lr){2-9}\cmidrule(l){10-10}
 & \multicolumn{1}{c}{GenEval} & \multicolumn{1}{c}{DPG-Bench} & \multicolumn{6}{c}{T2I-CompBench v1} & \\
\cmidrule(lr){2-2}\cmidrule(lr){3-3}\cmidrule(lr){4-9}
Method & Macro (\%) & Overall & Color & Shape & Texture & Spatial & Non-spatial & Complex & OCR score \\
\midrule
SD3.5-M & 68.41 & 84.12 & 0.79933 & 0.56098 & 0.73110 & 0.27216 & 0.31374 & 0.37447 & 0.5736 \\
\midrule
Sequential DGPO & 64.24 & 82.35 & 0.77977 & 0.50903 & 0.70444 & 0.24333 & 0.31137 & 0.36525 & 0.5574 \\
\textbf{RFlash} LeapAlign & \underline{67.02} & \underline{84.15} & \underline{0.79865} & \underline{0.55137} & \underline{0.73285} & \underline{0.28282} & \underline{0.31457} & \underline{0.37706} & \textbf{0.5739} \\
\textbf{RFlash} DRTune & \textbf{67.55} & \textbf{84.22} & \textbf{0.80065} & \textbf{0.55568} & \textbf{0.73371} & \textbf{0.28386} & \textbf{0.31490} & \textbf{0.37738} & \underline{0.5708} \\
\bottomrule
\end{tabular*}\par
\end{table}

\begin{table}[!htbp]
\centering
\caption{\textbf{Preference, alignment, and image quality.} We compare models on \mbox{DrawBench}~\cite{saharia2022imagen} and HPDv2~\cite{wu2023hpsv2,li2026mixgrpo}. CLIPScore measures text--image alignment on HPDv2.}
\label{tab:sd35_quality_preference}
\footnotesize
\setlength{\tabcolsep}{3pt}
\begin{tabular*}{\textwidth}{@{\extracolsep{\fill}}l*{8}{r}@{}}
\toprule
 & \multicolumn{5}{c}{Preference} & \multicolumn{1}{c}{\shortstack{Text--image\\alignment}} & \multicolumn{2}{c}{Image quality} \\
\cmidrule(lr){2-6}\cmidrule(lr){7-7}\cmidrule(l){8-9}
\multicolumn{9}{c}{DrawBench} \\
Method & ImageReward & PickScore & UnifiedReward & HPSv2.1 & HPSv3 & CLIPScore & Aesthetic & DeQA \\
\midrule
SD3.5-M & 0.8584 & 22.4074 & 3.1408 & \textemdash & \textemdash & \textemdash & 5.3992 & 4.1252 \\
\midrule
Sequential DGPO & 0.6615 & 22.1810 & 3.0115 & \textemdash & \textemdash & \textemdash & 5.3423 & \underline{4.0594} \\
\textbf{RFlash} LeapAlign & \textbf{0.8475} & \textbf{22.4333} & \underline{3.1353} & \textemdash & \textemdash & \textemdash & \underline{5.3485} & 4.0578 \\
\textbf{RFlash} DRTune & \underline{0.8461} & \underline{22.4282} & \textbf{3.1440} & \textemdash & \textemdash & \textemdash & \textbf{5.3574} & \textbf{4.0833} \\
\midrule
\multicolumn{9}{c}{HPDv2} \\
Method & ImageReward & PickScore & UnifiedReward & HPSv2.1 & HPSv3 & CLIPScore & Aesthetic & DeQA \\
\midrule
SD3.5-M & 1.0857 & 22.5501 & 3.5702 & 0.2978 & 12.4747 & 0.7201 & 6.0011 & 4.0342 \\
\midrule
Sequential DGPO & 0.9875 & 22.3284 & 3.5319 & 0.2888 & 11.7063 & 0.7075 & \textbf{5.9745} & \underline{3.9708} \\
\textbf{RFlash} LeapAlign & \underline{1.0668} & \underline{22.5712} & \underline{3.5636} & \underline{0.2937} & \underline{12.2114} & \textbf{0.7213} & 5.9593 & 3.9093 \\
\textbf{RFlash} DRTune & \textbf{1.0808} & \textbf{22.5927} & \textbf{3.5873} & \textbf{0.2972} & \textbf{12.5015} & \underline{0.7189} & \underline{5.9728} & \textbf{3.9727} \\
\bottomrule
\end{tabular*}\par
\smallskip
{\footnotesize\raggedright
  The scorers include UnifiedReward-7B v1.5~\cite{wang2025unified},
  HPSv3~\cite{ma2025hpsv3}, and the Aesthetic Predictor~\cite{schuhmann2022aesthetic}.\par}
\end{table}
\endgroup

\Needspace{10\baselineskip}
\subsection{Ablation Study}
\label{sec:exp_ablations}

\begingroup
\renewcommand{\arraystretch}{1.31}
\setlength{\intextsep}{10pt plus 1pt minus 1pt}
\begin{table}[!htbp]
\centering
\caption{Training data violation ratio ablation (\%).}
\label{tab:ablation_data}
\small
\setlength{\tabcolsep}{5pt}
\begin{tabularx}{\linewidth}{lYYYY}
\toprule
\textbf{Setting} & \textbf{none\,/\,min.\,/\,maj.} & \textbf{Acc.}\,$\uparrow$ & \textbf{Viol.}\,$\uparrow$ & \textbf{Min.\,/\,Maj.}\,$\uparrow$ \\
\midrule
Natural & 68.1\,/\,4.9\,/\,27.0 & 80.23 & 61.09 & 33.71\,/\,59.26 \\
PosRatio-Low & 64.8\,/\,7.1\,/\,28.2 & 80.54 & 61.28 & 37.28\,/\,58.37 \\
PosRatio-Mid & 59.7\,/\,8.8\,/\,31.5 & \textbf{80.74} & 62.66 & 36.61\,/\,60.00 \\
\rowcolor{rflashblue}
\textbf{PosRatio-High} & 49.1\,/\,11.9\,/\,39.0 & 80.62 & \textbf{67.28} & \textbf{40.62}\,/\,\textbf{63.30} \\
\bottomrule
\end{tabularx}
\end{table}

\noindent\textbf{Data Reweighting.}
Natural-distribution images contain only $4.9\%$ minor and $27.0\%$ major violations, causing direct training to miss subtle defects (see \cref{tab:ablation_data}). Reweighting training samples to $11.9\%$ minor and $39.0\%$ major violations boosts overall violation recall by $+6.19\%$ and minor recall by $+6.91\%$.

\begin{table}[!htbp]
\centering
\caption{Ablation study on readout head, slot layout, and query vector topology (\%).}
\label{tab:ablation_arch}
\small
\setlength{\tabcolsep}{5pt}
\begin{tabularx}{\linewidth}{lYYYY}
\toprule
\textbf{Method} & \textbf{Acc.}\,$\uparrow$ & \textbf{Viol. Rec.}\,$\uparrow$ & \textbf{Min.\,/\,Maj.}\,$\uparrow$ & \textbf{Human $\rho$}\,$\uparrow$ \\
\midrule
H01 & 88.79 & 84.64 & 44.54\,/\,83.21 & 0.5369 \\
\midrule
Frozen-LM-Head & 88.64 & 84.07 & 42.31\,/\,83.00 & 0.5369 \\
Vocab-Expand & 88.75 & 84.17 & 43.17\,/\,82.80 & 0.5352 \\
Adjacent & 88.82 & 84.52 & \textbf{45.87}\,/\,82.67 & \textbf{0.5405} \\
H03 & 88.82 & 84.14 & 42.36\,/\,82.69 & 0.5358 \\
\rowcolor{rflashblue}
\textbf{H19} & \textbf{88.96} & \textbf{86.19} & 42.69\,/\,\textbf{84.52} & 0.5370 \\
\bottomrule
\end{tabularx}
\end{table}

\begin{table}[!htbp]
\centering
\caption{Stage-2 reasoning loss weight $w_{\text{rsn}}$ ablation (\%).}
\label{tab:ablation_wrsn}
\small
\setlength{\tabcolsep}{5pt}
\begin{tabularx}{\linewidth}{lYYYY}
\toprule
\textbf{Weight $w_{\text{rsn}}$} & \textbf{Acc.}\,$\uparrow$ & \textbf{Viol. Rec.}\,$\uparrow$ & \textbf{Min.\,/\,Maj.}\,$\uparrow$ & \textbf{Human $\rho$}\,$\uparrow$ \\
\midrule
$w_{\text{rsn}} = 0$ & 88.69 & 84.08 & 42.42\,/\,82.62 & 0.5358 \\
$w_{\text{rsn}} = 0.1$ & 88.57 & 83.79 & 42.32\,/\,82.36 & 0.5368 \\
$w_{\text{rsn}} = 0.5$ & \textbf{88.82} & \textbf{84.64} & \textbf{43.92}\,/\,\textbf{83.16} & 0.5381 \\
$w_{\text{rsn}} = 1.0$ & 88.43 & 84.42 & 43.09\,/\,82.76 & 0.5403 \\
$w_{\text{rsn}} = 3.0$ & 88.54 & 83.78 & 42.12\,/\,82.18 & \textbf{0.5405} \\
\bottomrule
\end{tabularx}
\end{table}
\endgroup

\noindent\textbf{Training Design.}
We ablate three Stage~2 components:
(1) \emph{Learnable tokens and layout} (\cref{tab:ablation_arch}): replacing dedicated heads with a frozen LM head or expanded vocabulary lowers recall and human correlation; placing tokens adjacent to each question lifts minor recall ($44.54\% \to 45.87\%$) and human $\rho$ ($0.5369 \to 0.5405$); and upgrading from 1 shared token to 19 independent tokens raises violation recall ($84.64\% \to 86.19\%$) and accuracy ($88.96\%$) by avoiding cross-question interference.
(2) \emph{Reasoning weight $w_{\text{rsn}}$} (see \cref{tab:ablation_wrsn}): removing auxiliary rationale loss ($w_{\text{rsn}} = 0$) gives $\rho = 0.5358$, whereas $w_{\text{rsn}} = 0.5$ yields peak accuracy ($88.82\%$) and recall ($84.64\%$), and $w_{\text{rsn}} = 1.0\text{--}3.0$ raises human correlation to $0.5403\text{--}0.5405$.
(3) \emph{Two-step MLP vs.\ 3-class head} (\cref{tab:main_offline}): replacing the flat 3-class head (RFlash-3Class) with separate detection and severity heads (RFlash-2Class) lifts violation recall from $90.63\%$ to $91.54\%$; feeding detection features $\bm{v}_i^A$ into the severity head in RFlash achieves the highest recall ($91.76\%$) and human $\rho$ ($0.5420$).

\Needspace{12\baselineskip}
\begin{figure}[!htb]
\centering
\captionsetup{skip=5pt,justification=raggedright}
\begin{minipage}[b]{0.483\linewidth}
  \centering
  \includegraphics[width=\linewidth]{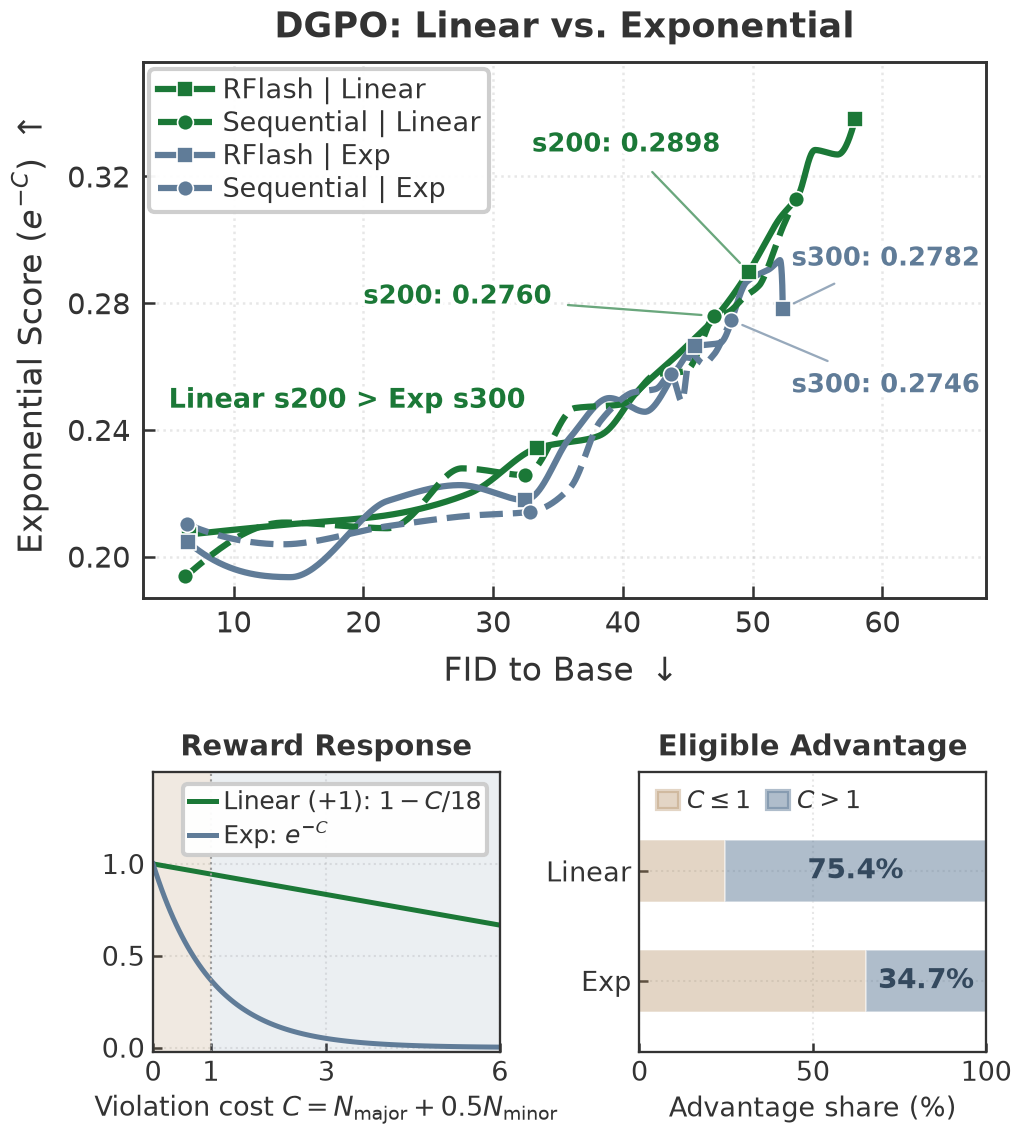}
  \caption{Ablation of linear vs.\ exponential reward in DGPO training.}
  \label{fig:reward_ablation}
\end{minipage}\hfill
\begin{minipage}[b]{0.483\linewidth}
  \centering
  \includegraphics[width=\linewidth]{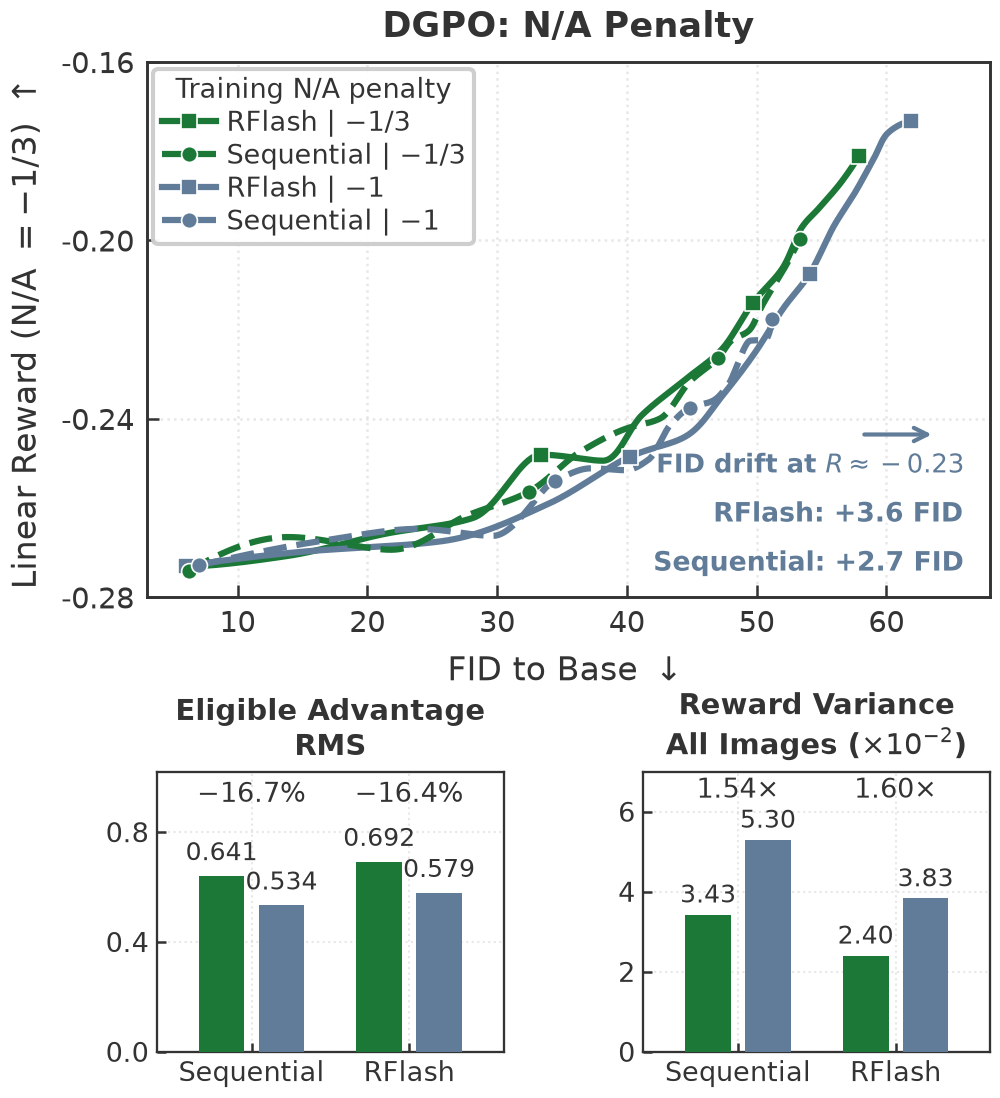}
  \caption{Ablation of $-1/3$ vs.\ $-1$ N/A penalty in DGPO training.}
  \label{fig:reward_ablation_na}
\end{minipage}
\end{figure}

\noindent\textbf{RL Reward Design.}
We compare three reward formulations under 300-step DGPO (\cref{fig:reward_ablation,fig:reward_ablation_na}): (i) linear average with $-1/3$ N/A penalty, (ii) original exponential score $\exp\bigl(\sum_i s_i\bigr)$, and (iii) linear average with $-1$ N/A penalty.

(1) \emph{Linear vs.\ exponential reward} (\cref{fig:reward_ablation}): with violation cost $C = -\sum_{i=1}^{18} s_i$, the exponential score $e^{-C}$ vanishes for $C > 1$, leaving multi-violation images with only $34.7\%$ of the advantage weight ($65.3\%$ monopolized by $C \le 1$ samples). Linear averaging raises the $C > 1$ advantage share to $75.4\%$, enabling 200-step linear training on Sequential and RFlash ($0.2760$ and $0.2898$) to beat 300-step exponential training ($0.2746$ and $0.2782$) even under the exponential metric itself.

(2) \emph{N/A penalty ($-1/3$ vs.\ $-1$)} (\cref{fig:reward_ablation_na}): an outlier $-1$ penalty inflates batch reward variance by $1.54\times$ and $1.60\times$ on Sequential and RFlash, diluting eligible-image advantage RMS by $16.7\%$ and $16.4\%$ and shifting Reward--FID curves toward higher FID. Setting the penalty to $-1/3$ matches the lower bound of eligible rewards, eliminating variance inflation for higher rewards and lower FID drift.

\section{Conclusion}
\label{sec:conclusion}

\noindent We presented RFlash, a visual reward model that converts multi-step sequential VLM evaluation into single-pass parallel prediction, resolving high latency, sampling variance, discrete ties, and the lack of direct image gradients. By internalizing reasoning during training and predicting per-question conditional probabilities via dedicated learnable placeholders at inference without text generation, RFlash accelerates evaluation by $8.6\times$ while achieving $91.76\%$ violation recall and stronger human correlation than its sequential teacher. In online image RL, RFlash speeds up group-based training by $2.73\times$ with faster convergence and no extra reward hacking, and provides direct image gradients for gradient-based RL to achieve higher visual quality with substantially lower distribution drift. Future work will extend single-pass parallel QA rewards to video physical-consistency evaluation and multi-turn visual editing RL.

\clearpage
\endgroup
\setlength{\bibsep}{4.5pt plus 1pt minus 1pt}
\bibliographystyle{unsrtnat}
\bibliography{main}

@inproceedings{hessel2021clipscore,
  title={{CLIPScore: A Reference-free Evaluation Metric for Image Captioning}},
  author={Hessel, Jack and Holtzman, Ari and Forbes, Maxwell and Le Bras, Ronan and Choi, Yejin},
  booktitle={EMNLP},
  year={2021}
}

@article{wu2023hpsv2,
  title={{Human Preference Score v2: A Solid Benchmark for Evaluating Human Preferences of Text-to-Image Synthesis}},
  author={Wu, Xiaoshi and Hao, Yiming and Sun, Keqiang and Chen, Yixiong and Zhu, Feng and Zhao, Rui and Li, Hongsheng},
  journal={arXiv preprint arXiv:2306.09341},
  year={2023}
}

@inproceedings{kirstain2023pickapic,
  title={{Pick-a-Pic: An Open Dataset of User Preferences for Text-to-Image Generation}},
  author={Kirstain, Yuval and Polyak, Adam and Singer, Uriel and Matiana, Shahbuland and Penna, Joe and Levy, Omer},
  booktitle={NeurIPS},
  year={2023}
}

@inproceedings{liu2023geval,
  title={{G-Eval: NLG Evaluation using GPT-4 with Better Human Alignment}},
  author={Liu, Yang and Iter, Dan and Xu, Yichong and Wang, Shuohang and Xu, Ruochen and Zhu, Chenguang},
  booktitle={EMNLP},
  year={2023}
}

@inproceedings{wu2023qalign,
  title={{Q-Align: Teaching LMMs for Visual Scoring via Discrete Text-Defined Levels}},
  author={Wu, Haoning and Zhang, Zicheng and Zhang, Weixia and Chen, Chaofeng and Liao, Liang and Li, Chunyi and Gao, Yixuan and Wang, Annan and Zhang, Erli and Sun, Wenxiu and Yan, Qiong and Min, Xiongkuo and Zhai, Guangtao and Lin, Weisi},
  booktitle={ICML},
  year={2024}
}

@inproceedings{lin2024vqascore,
  title={{Evaluating Text-to-Visual Generation with Image-to-Text Generation}},
  author={Lin, Zhiqiu and Pathak, Deepak and Li, Baiqi and Li, Jiayao and Xia, Xide and Neubig, Graham and Zhang, Pengchuan and Ramanan, Deva},
  booktitle={ECCV},
  year={2024}
}

@inproceedings{you2025deqascore,
  title={{Teaching Large Language Models to Regress Accurate Image Quality Scores using Score Distribution}},
  author={You, Zhiyuan and Cai, Xin and Gu, Jinjin and Xue, Tianfan and Dong, Chao},
  booktitle={CVPR},
  year={2025}
}

@inproceedings{xu2026visionreward,
  title={{VisionReward: Fine-Grained Multi-Dimensional Human Preference Learning for Image and Video Generation}},
  author={Xu, Jiazheng and Huang, Yu and Cheng, Jiale and Yang, Yuanming and Xu, Jiajun and Wang, Yuan and Duan, Wenbo and Yang, Shen and Jin, Qunlin and Li, Shurun and Teng, Jiayan and Yang, Zhuoyi and Zheng, Wendi and Liu, Xiao and Ding, Ming and Zhang, Xiaohan and Gu, Xiaotao and Huang, Shiyu and Huang, Minlie and Tang, Jie and Dong, Yuxiao},
  booktitle={AAAI},
  year={2026}
}

@article{wang2025unifiedreward,
  title={{Unified Multimodal Chain-of-Thought Reward Model through Reinforcement Fine-Tuning}},
  author={Wang, Yibin and Li, Zhimin and Zang, Yuhang and Wang, Chunyu and Lu, Qinglin and Jin, Cheng and Wang, Jiaqi},
  journal={arXiv preprint arXiv:2505.03318},
  year={2025}
}

@article{he2025videoscore2,
  title={{VideoScore2: Think before You Score in Generative Video Evaluation}},
  author={He, Xuan and Jiang, Dongfu and Nie, Ping and Liu, Minghao and Jiang, Zhengxuan and Su, Mingyi and Ma, Wentao and Lin, Junru and Ye, Chun and Lu, Yi and Wu, Keming and others},
  journal={arXiv preprint arXiv:2509.22799},
  year={2025}
}

@inproceedings{fu2026terravis,
  title={{TerraVis: Towards Evaluation of World-Grounded Visual Consistency in Text-to-Image Generation via MLLM Workflows}},
  author={Fu, Shuai and Gu, Jing and Zhou, Jian and Duan, Zicheng and Zhou, Gengze and Wu, Qi},
  booktitle={NeurIPS Datasets and Benchmarks},
  year={2026}
}

@inproceedings{wang2024armorm,
  title={{Interpretable Preferences via Multi-Objective Reward Modeling and Mixture-of-Experts}},
  author={Wang, Haoxiang and Xiong, Wei and Xie, Tengyang and Zhao, Han and Zhang, Tong},
  booktitle={EMNLP},
  year={2024}
}

@inproceedings{he2024videoscore,
  title={{VideoScore: Building Automatic Metrics to Simulate Fine-grained Human Feedback for Video Generation}},
  author={He, Xuan and Jiang, Dongfu and Zhang, Ge and Ku, Max and Soni, Achint and Siu, Sherman and Chen, Haonan and Chandra, Abhranil and Jiang, Ziyan and Arulraj, Aaran and Wang, Kai and others},
  booktitle={EMNLP},
  year={2024}
}

@inproceedings{wu2025editreward,
  title={{EditReward: A Human-Aligned Reward Model for Instruction-Guided Image Editing}},
  author={Wu, Keming and Jiang, Sicong and Ku, Max and Nie, Ping and Liu, Minghao and Chen, Wenhu},
  booktitle={ICLR},
  year={2026}
}

@inproceedings{yang2024grm,
  title={{Regularizing Hidden States Enables Learning Generalizable Reward Model for LLMs}},
  author={Yang, Rui and Ding, Ruomeng and Lin, Yong and Zhang, Huan and Zhang, Tong},
  booktitle={NeurIPS},
  year={2024}
}

@article{yang2026jrm,
  title={{Joint Reward Modeling: Internalizing Chain-of-Thought for Efficient Visual Reward Models}},
  author={Yang, Yankai and Long, Yancheng and Wei, Hongyang and Chen, Wei and Zhang, Tianke and Jiang, Kaiyu and Fan, Haonan and Liu, Changyi and Chen, Jiankang and Tang, Kaiyu and Wen, Bin and Yang, Fan and Gao, Tingting and Li, Han and Yang, Shuo},
  journal={arXiv preprint arXiv:2602.07533},
  year={2026}
}

@article{jin2026zreward,
  title={{Z-Reward: Beyond Scalar Rewards by Internalizing Reasoning into Score Distributions}},
  author={Jin, Xin and Cai, Huanqia and Li, Zhen and Zhan, Zechao and Jiang, Dengyang and Hao, Aiming and Jiang, Yuming and Yang, Xiangpeng and Guo, Chunle and Gao, Peng and Cheng, Ming-Ming and Hoi, Steven C. H.},
  journal={arXiv preprint arXiv:2606.09076},
  year={2026}
}

@article{cai2026checkdistill,
  title={{CheckDistill: Adaptive Checklist Distillation for Efficient Distributional Reward Modeling in Image Editing}},
  author={Cai, Yaqi and Gao, Zuan and Chen, Mengting and Li, Wei and Zheng, Bo},
  journal={arXiv preprint arXiv:2610.26740},
  year={2026}
}

@article{liu2025videoreward,
  title={{Improving Video Generation with Human Feedback}},
  author={Liu, Jie and Liu, Gongye and Liang, Jiajun and Yuan, Ziyang and Liu, Xiaokun and Zheng, Mingwu and Wu, Xiele and Wang, Qiulin and Qin, Wenyu and Xia, Menghan and Wang, Xintao and Liu, Xiaohong and Yang, Fei and Wan, Pengfei and Zhang, Di and Gai, Kun and Yang, Yujiu and Ouyang, Wanli},
  journal={arXiv preprint arXiv:2501.13918},
  year={2025}
}

@article{wang2026descore,
  title={{Think, then Score: Decoupled Reasoning and Scoring for Video Reward Modeling}},
  author={Wang, Yuan and Li, Ouxiang and Xu, Yulong and Liao, Borui and Liang, Jiajun and Li, Jinghan and Wang, Meng and Wang, Xintao and Wan, Pengfei and Liu, Kuien and Wang, Xiang},
  journal={arXiv preprint arXiv:2605.05922},
  year={2026}
}

@article{liu2025flowgrpo,
  title={{Flow-GRPO: Training Flow Matching Models via Online RL}},
  author={Liu, Jie and Liu, Gongye and Liang, Jiajun and Li, Yangguang and Liu, Jiaheng and Wang, Xintao and Wan, Pengfei and Zhang, Di and Ouyang, Wanli},
  journal={arXiv preprint arXiv:2505.05470},
  year={2025}
}

@inproceedings{luo2025dgpo,
  title={{Reinforcing Diffusion Models by Direct Group Preference Optimization}},
  author={Luo, Yihong and Hu, Tianyang and Tang, Jing},
  booktitle={ICLR},
  year={2026}
}

@inproceedings{zheng2026diffusionnft,
  title={{DiffusionNFT: Online Diffusion Reinforcement with Forward Process}},
  author={Zheng, Kaiwen and Chen, Huayu and Ye, Haotian and Wang, Haoxiang and Zhang, Qinsheng and Jiang, Kai and Su, Hang and Ermon, Stefano and Zhu, Jun and Liu, Ming-Yu},
  booktitle={ICLR},
  year={2026}
}

@inproceedings{clark2024draft,
  title={{Directly Fine-Tuning Diffusion Models on Differentiable Rewards}},
  author={Clark, Kevin and Vicol, Paul and Swersky, Kevin and Fleet, David J.},
  booktitle={ICLR},
  year={2024}
}

@inproceedings{wu2024drtune,
  title={{Deep Reward Supervisions for Tuning Text-to-Image Diffusion Models}},
  author={Wu, Xiaoshi and Hao, Yiming and Zhang, Manyuan and Sun, Keqiang and Huang, Zhaoyang and Song, Guanglu and Liu, Yu and Li, Hongsheng},
  booktitle={ECCV},
  year={2024}
}

@article{leapalign2025,
  title={{LeapAlign: Post-Training Flow Matching Models at Any Generation Step by Building Two-Step Trajectories}},
  author={Liang, Zhanhao and Yang, Tao and Wu, Jie and Feng, Chengjian and Zheng, Liang},
  journal={arXiv preprint arXiv:2604.15311},
  year={2026}
}

@inproceedings{xu2023imagereward,
  title={{ImageReward: Learning and Evaluating Human Preferences for Text-to-Image Generation}},
  author={Xu, Jiazheng and Liu, Xiao and Wu, Yuchen and Tong, Yuxuan and Li, Qinkai and Ding, Ming and Tang, Jie and Dong, Yuxiao},
  booktitle={NeurIPS},
  year={2023}
}

@inproceedings{luo2025editscore,
  title={{EditScore: Unlocking Online RL for Image Editing via High-Fidelity Reward Modeling}},
  author={Luo, Xin and Wang, Jiahao and Wu, Chenyuan and Xiao, Shitao and Jiang, Xinjie and Lian, Defu and Zhang, Jiajun and Liu, Dong and Liu, Zheng},
  booktitle={ICLR},
  year={2026}
}

@article{long2026spatialreward,
  title={{SpatialReward: Bridging the Perception Gap in Online RL for Image Editing via Explicit Spatial Reasoning}},
  author={Long, Yancheng and Yang, Yankai and Wei, Hongyang and Chen, Wei and Zhang, Tianke and Fan, Haonan and Liu, Changyi and Jiang, Kaiyu and Chen, Jiankang and Tang, Kaiyu and Wen, Bin and Yang, Fan and Gao, Tingting and Li, Han and Yang, Shuo},
  journal={arXiv preprint arXiv:2602.07458},
  year={2026}
}

@article{wang2026rationalrewards,
  title={{RationalRewards: Reasoning Rewards Scale Visual Generation Both Training and Test Time}},
  author={Wang, Haoran and Wei, Cong and Ren, Weiming and Liu, J. and Lin, Feng and Chen, Wenhu},
  journal={arXiv preprint arXiv:2604.11626},
  year={2026}
}

@inproceedings{ouyang2022instructgpt,
  title={{Training Language Models to Follow Instructions with Human Feedback}},
  author={Ouyang, Long and Wu, Jeffrey and Jiang, Xu and Almeida, Diogo and Wainwright, Carroll and Mishkin, Pamela and Zhang, Chong and Agarwal, Sandhini and Slama, Katarina and Ray, Alex and others},
  booktitle={NeurIPS},
  year={2022}
}

@article{shao2024grpo,
  title={{DeepSeekMath: Pushing the Limits of Mathematical Reasoning in Open Language Models}},
  author={Shao, Zhihong and Wang, Peiyi and Zhu, Qihao and Xu, Runxin and Song, Junxiao and Bi, Xiao and Zhang, Haowei and Zhang, Mingchuan and Li, Y. K. and Wu, Y. and Guo, Daya},
  journal={arXiv preprint arXiv:2402.03300},
  year={2024}
}

@article{guo2025deepseekr1,
  title={{DeepSeek-R1: Incentivizing Reasoning Capability in LLMs via Reinforcement Learning}},
  author={Guo, Daya and Yang, Dejian and Zhang, Haowei and Song, Junxiao and Zhang, Ruoyu and Xu, Runxin and Zhu, Qihao and Ma, Shirong and Wang, Peiyi and Bi, Xiao and others},
  journal={arXiv preprint arXiv:2501.12948},
  year={2025}
}

@inproceedings{black2024ddpo,
  title={{Training Diffusion Models with Reinforcement Learning}},
  author={Black, Kevin and Janner, Michael and Du, Yilun and Kostrikov, Ilya and Levine, Sergey},
  booktitle={ICLR},
  year={2024}
}

@inproceedings{fan2023dpok,
  title={{DPOK: Reinforcement Learning for Fine-Tuning Text-to-Image Diffusion Models}},
  author={Fan, Ying and Watkins, Olivia and Du, Yuqing and Liu, Hao and Ryu, Moonkyung and Boutilier, Craig and Abbeel, Pieter and Ghavamzadeh, Mohammad and Lee, Kangwook and Lee, Kimin},
  booktitle={NeurIPS},
  year={2023}
}

@inproceedings{ghosh2023geneval,
  title={{GenEval: An object-focused framework for evaluating text-to-image alignment}},
  author={Ghosh, Dhruba and Hajishirzi, Hannaneh and Schmidt, Ludwig},
  booktitle={NeurIPS},
  pages={52132--52152},
  year={2023}
}

@article{hu2024ella,
  title={{ELLA: Equip diffusion models with LLM for enhanced semantic alignment}},
  author={Hu, Xiwei and Wang, Rui and Fang, Yixiao and Fu, Bin and Cheng, Pei and Yu, Gang},
  journal={arXiv preprint arXiv:2403.05135},
  year={2024}
}

@inproceedings{huang2023t2icompbench,
  title={{T2I-CompBench: A comprehensive benchmark for open-world compositional text-to-image generation}},
  author={Huang, Kaiyi and Sun, Kaiyue and Xie, Enze and Li, Zhenguo and Liu, Xihui},
  booktitle={NeurIPS},
  pages={78723--78747},
  year={2023}
}

@inproceedings{li2026mixgrpo,
  title={{MixGRPO: Unlocking flow-based GRPO efficiency with mixed ODE-SDE}},
  author={Li, Junzhe and Cui, Yutao and Huang, Tao and others},
  booktitle={ECCV},
  pages={231--248},
  year={2026}
}

@inproceedings{ma2025hpsv3,
  title={{HPSv3: Towards wide-spectrum human preference score}},
  author={Ma, Yuhang and Wu, Xiaoshi and Sun, Keqiang and Li, Hongsheng},
  booktitle={ICCV},
  pages={15086--15095},
  year={2025}
}

@misc{qwen2026image21,
  title={{Qwen-Image-2.1}},
  author={{Qwen Team}},
  howpublished={Official model card, \texttt{Qwen/Qwen-Image-2.1}, rev.~\texttt{d26bb61}},
  year={2026}
}

@inproceedings{saharia2022imagen,
  title={{Photorealistic text-to-image diffusion models with deep language understanding}},
  author={Saharia, Chitwan and Chan, William and Saxena, Saurabh and others},
  booktitle={NeurIPS},
  pages={36479--36494},
  year={2022}
}

@misc{schuhmann2022aesthetic,
  title={{Improved Aesthetic Predictor}},
  author={Schuhmann, Christoph},
  howpublished={Software and CLIP ViT-L/14 regression weights, rev.~\texttt{61f2f07}},
  year={2022}
}

@misc{stability2024sd35,
  title={{Stable Diffusion 3.5 Medium}},
  author={{Stability AI}},
  howpublished={Official model card},
  year={2024}
}

@article{wang2025unified,
  title={{Unified reward model for multimodal understanding and generation}},
  author={Wang, Yibin and Zang, Yuhang and Li, Hao and Jin, Cheng and Wang, Jiaqi},
  journal={arXiv preprint arXiv:2503.05236},
  year={2025}
}

@inproceedings{luo2025tdm,
  title={{Learning Few-Step Diffusion Models by Trajectory Distribution Matching}},
  author={Luo, Yihong and Hu, Tianyang and Sun, Jiacheng and Cai, Yujun and Tang, Jing},
  booktitle={ICCV},
  pages={17719--17728},
  year={2025},
  eprint={2503.06674},
  archivePrefix={arXiv}
}

@inproceedings{luo2026tdmr1,
  title={{TDM-R1: Reinforcing Few-Step Diffusion Models with Non-Differentiable Reward}},
  author={Luo, Yihong and Hu, Tianyang and Luo, Weijian and Tang, Jing},
  booktitle={ICML},
  pages={82382--82399},
  year={2026},
  eprint={2603.07700},
  archivePrefix={arXiv}
}

@article{luo2026itdm,
  title={{Reinforcing Diffusion Models by Instantaneous Trajectory Distribution Matching}},
  author={Luo, Yihong},
  journal={arXiv preprint arXiv:2611.30986},
  year={2026}
}

@inproceedings{luo2025rewardinstruct,
  title={{Reward-Instruct: A Reward-Centric Approach to Fast Photo-Realistic Image Generation}},
  author={Luo, Yihong and Hu, Tianyang and Luo, Weijian and Kawaguchi, Kenji and Tang, Jing},
  booktitle={NeurIPS},
  pages={166708--166733},
  year={2025}
}

@article{luo2026vatdm,
  title={{VA-TDM: A Unified View for Improving Few-Step Diffusion Models by Velocity Adversarial Distillation}},
  author={Luo, Yihong and Pang, Tianyu and Hu, Tianyang},
  journal={arXiv preprint arXiv:2611.06796},
  year={2026}
}

\end{document}